\documentclass{SAIC}

\usepackage{booktabs}
\usepackage{graphicx}
\usepackage{amsmath,amssymb}
\usepackage{pifont,xcolor}
\usepackage{subfig}
\usepackage{multicol}
\newcommand{\cmark}{\ding{51}}
\newcommand{\xmark}{\ding{55}}
\providecommand{\TBD}{\textbf{\textcolor{red}{TBD}}}
\usepackage[table, svgnames, dvipsnames]{xcolor}
\usetikzlibrary{positioning,fit,backgrounds,calc,arrows.meta}
 \tikzset{
  tok/.style={draw=black!35, rounded corners=1.2pt, minimum width=0.40cm,
              minimum height=0.30cm, inner sep=0pt, font=\tiny, anchor=center},
  gf/.style={tok, fill=gtF},
  nf/.style={tok, fill=nzF},
  ga/.style={tok, fill=gtA},
  na/.style={tok, fill=nzA},
  au/.style={tok, fill=auxC},
  dts/.style={inner sep=0pt, font=\tiny, anchor=center},
  dit/.style={draw=black!45, rounded corners=2.5pt, fill=white,
              minimum height=0.50cm, inner sep=2.5pt, font=\scriptsize, anchor=center},
  mask/.style={draw=black!45, dashed, dash pattern=on 2pt off 1.6pt,
               rounded corners=3pt, inner sep=3.2pt},
  pcap/.style={font=\scriptsize, anchor=north},
  ttl/.style={font=\small, anchor=south},
  kv/.style={-{Latex[length=3pt]}, draw=black!60, line width=0.4pt},
}

\definecolor{gtF}{HTML}{6FA8DC}
\definecolor{nzF}{HTML}{C9DAF8}
\definecolor{gtA}{HTML}{F1C232}
\definecolor{nzA}{HTML}{FCE5B0}
\definecolor{auxC}{HTML}{B4A7D6}
\definecolor{auxL}{HTML}{DCD3EE}

\usepackage{booktabs,graphicx,amsmath,amssymb,pifont,xcolor,multirow,multicol}
\providecommand{\TBD}{\textbf{\textcolor{red}{TBD}}}

\newcommand{\Lact}{\mathcal{L}_{\text{act}}}
\newcommand{\Limg}{\mathcal{L}_{\text{img}}}

\newcommand{\sg}{\operatorname{sg}}

\usepackage{wrapfig}

\title{ DAGR-WAM \vspace{-25pt} \\ Delayed Action-Gradient Release \\ for World Action Models}
\author{Enrique Sanchez}
\author{Brais Martinez}
\author{Isma Hadji}
\author{Georgios Tzimiropoulos}
\affiliation{Samsung AI Center - Cambridge}
\metadata[Keywords]{\parbox[t]{\dimexpr\linewidth-4.2cm\relax}{World Action Models}}

\abstract{\textbf{Abstract} World Action Models (WAMs) build on strong video generators or image editing backbones to condition an action policy network, in a joint training with two different objectives. The visual backbone aims to reconstruct the future video frames, whereas the action policy aims to regress the actions that occur between the current and the next observations. While the action policy network gets updated through the action loss alone, the backbone receives gradient updates from both the visual and action losses. 

In this paper, we argue that conflating these two signals to update the backbone early in training causes a considerable damage to it; which persistently affects the training of the network. To alleviate this issue, we propose a training recipe based on Delayed Action-Gradient Release (DAGR), consisting of blocking the gradient of the action loss to reach the backbone for a sufficiently large number of training iterations, followed by a full release to continue the training. This approach allows the action policy to be trained using the visual features, and the visual backbone to first adapt to the environment before adapting to the action policy needs. Through extensive ablation studies, we show that a) backbone adaptation is the main reason behind the sub-par performance, and b) alternatives based on freeze-then-tune, gradient scaling, or linear ramp do not address the specific challenge of the joint training of WAMs. 

We show how our approach improves robustness and zero-shot generalization across a variety of backbones and variants: on LIBERO-Plus, using our reproduced ImageWAM, we go from 81.8 to 87.8 using FLUX.2-4B, and from 84.8 to 88.3 using FLUX.2-9B, using exactly the same training configurations.   
}

\begin{document}

\maketitle

\section{Introduction}
\label{sec:intro}

World Action Models couple a predictive video/image generative model with an action policy network, in a joint framework whereby the former predicts how the world changes due to the potential actions carried by the policy, and the latter selects the best actions conditioned on the current observation and that the world model has imagined. This ``imagine-then-execute" approach requires full video generation at test time: the action policy reads a KV-cache computed from the last denoising video/image step. However, fully denoising a video chunk at inference is an expensive operation, and alternatives based on partial denoising have lately been proposed~\cite{yuan2026fastwam,zhang2026imagewam,ma2026fasterwam,zhao2026fasterwam,ma2026geosemwam}. These works maintain the video/image denoising during training, as a mere auxiliary loss enforcing that the video/image backbone represents the world dynamics, while serving a good readout for the action policy. 

In this setting, however, many practical designs need consideration to bypass the training/inference mismatch for what the action policy will condition on. While some works simply accept this mismatch and try to overcome it with better training, other recent approaches observe that the action policy can be conditioned on the footprint left by the clean, visual conditioning tokens, rather than on the target noisy visual tokens. This design comes by simply removing the attention between the action tokens and the noisy future latents. While effectively detaching the video and action losses to prevent the ``future observation" leakage into the action policy, an entanglement problem still persists: both losses reach simultaneously the video/image backbone, i.e. the video/image backbone is updated simultaneously by the gradient of the denoising loss as well as by the gradient of the action loss. Without care, these gradients can cause the backbone not to be able to adapt to the new environment while providing meaningful features to the action policy, harming the learning and making it hard to recover and adapt to the target task in later stages.

\begin{wrapfigure}[21]{R}{0.5\textwidth}
    \begin{center}
    \vspace{-7pt}
   \includegraphics[width=0.91\linewidth]{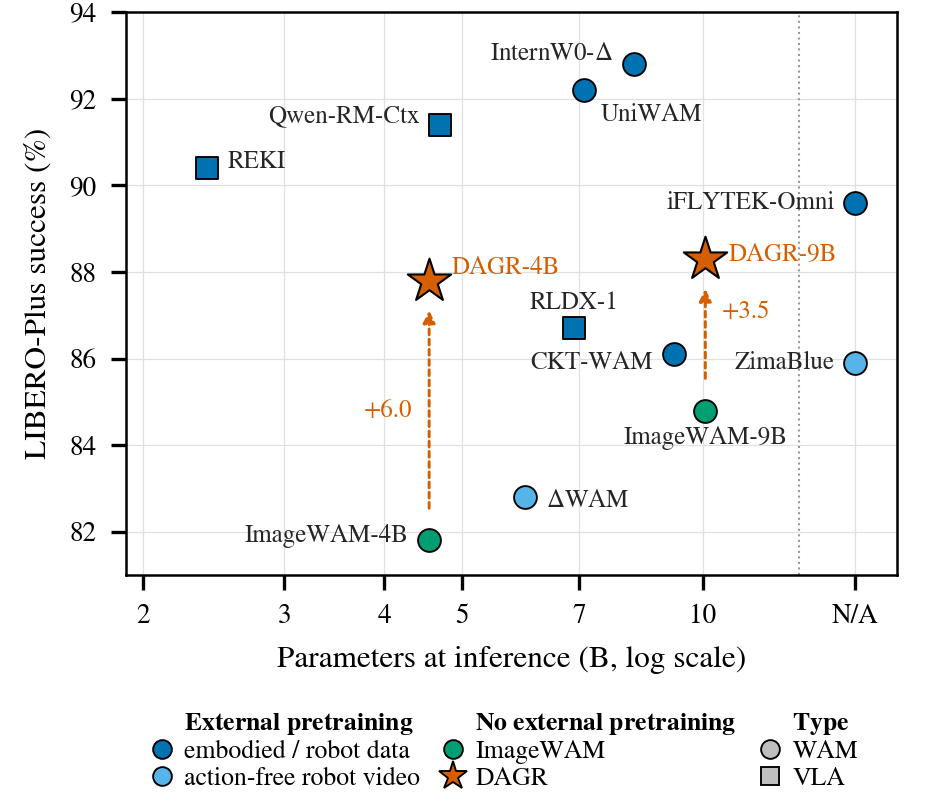}
   \caption{Model parameters vs performance on LIBERO-Plus tradeoff of existing VLAs, and WAMs. Our training recipe lifts ImageWAM's 81.8\% to 87.8\%, without the use of external pretraining data. \vspace{-12pt}}
   \label{fig:abs}
   \end{center}
\end{wrapfigure}

In this paper, we hypothesize that the backbone should first adapt to the target task while providing features to the action policy. To this end, we propose a Delayed Action-Gradient Release approach to training a WAM, whereby the gradient of the action loss is blocked when updating the backbone parameters for a sufficiently long training stage, to then be released to finally adapt to what the action policy requires from it. Using ImageWAM~\cite{zhang2026imagewam} as our base architecture, we observe that this simple training recipe consistently lifts performance on the zero-shot setting of LIBERO-Plus, across a variety of backbones (see \cref{fig:abs}). 
We then conduct an exhaustive series of ablation studies to a) demonstrate that the early adaptation of the backbone to the environment is crucial to increase performance, and that b) alternatives based on gradient-scaling, longer training, or freezing-then-tuning point to different root causes that show not to have the same impact as that of adapting the backbone first within the joint training framework. 
\vspace{-3pt}

\section{Related work}\label{sec:related}

\paragraph{VLAs and World Action Models.}
Vision-language-action models (VLAs) map observations and task instructions to actions using large VLMs pretrained on robot data or cross-embodiment corpora~\cite{brohan2023rt1,zitkovich2023rt2,octo2024,kim2024openvla,kim2025oft,black2025pi0,pi052025,nvidia2025gr00t,zheng2026xvla,khazatsky2024droid}. VLMs rely on current observations to plan future actions, and often lack a deep understanding of the physical environment and how this evolves upon selected actions. Different from VLAs, World Action Models (WAMs) couple a World Model with an action policy, in a joint training where the goal is to predict how the world evolves and what actions cause such changes. Early WAM methods work in an ``imagine-then-execute" paradigm, by generating first future videos or subgoal images that are turned into actions through inverse dynamics (IDMs)~\cite{du2023unipi,black2024susie,ko2024avdc,yang2024unisim,wu2024gr1,cheang2024gr2,tian2025seer,hu2025vpp,ye2026dreamzero,kim2026cosmospolicy,li2026lingbotva,bi2026motus,motubrain2026,ye2026gigaworldpolicy}. The most recent example is LingBot-VA~\cite{li2026lingbotva}, a latent-action model that builds on a video diffusion model pretrained on unlabeled video (WAN~\cite{wan2025}), to which an action policy with similar architecture is attached. LingBot-VA follows an IDM approach: the video generator first ``imagines" the future frames, and the action policy selects the corresponding actions conditioned on both the current video chunk and the imagined one. 

\paragraph{Efficient WAMs.}
While IDM-based WAMs have shown strong performance, their deployment is often prohibitive, because of the need to fully denoise a video chunk at inference for the action policy to execute. To circumvent this limitation, different alternatives to video-based World Models have been proposed. Some build on JEPA-style approaches through feature alignment (e.g. Being-H0.7~\cite{luo2026beingh07latentworldactionmodel}, VLA-JEPA~\cite{sun2026vlajepaenhancingvisionlanguageactionmodel}, LeWAM~\cite{hegde2026lewam}), whereas others question the need of fully denoising a video chunk at test time. LingBot-VA observed this limitation and proposed a partial denoising scheme along with asynchronous decoding to reduce the number of denoising steps. FastWAM~\cite{yuan2026fastwam} questioned whether the action policy needs to attend to the future observations, finding that a good part of the video world model's capacity is encoded in the current observation's encoding. By blocking the attention between the action tokens and target video tokens, the action policy can dispense with the video denoising; a single forward pass to the video backbone suffices to generate the conditioning tokens for the action model. The training remains unchanged: the model learns to produce a future video chunk and the actions all together: only the attention mask is changed. This discovery settled the video prediction task as an auxiliary objective for policy learning, and many recent works built on this paradigm. Some methods sparsify or truncate imagination~\cite{wang2026glancewam,zhao2026fasterwam}, distill multi-step video or action generation into a single step~\cite{lv2026realtimewam,akbari2026flashwam,dido2026,zhou2026whatmakeswams}, shrink the action expert to one layer~\cite{ma2026fasterwam}, or plan progressively in visual space~\cite{zhang2026prowam}. In this line, ImageWAM~\cite{zhang2026imagewam} replaces the video backbone with an image-editing model that predicts one endpoint frame. ImageWAM leverages on a pretrained image-editing backbone (FLUX.2~\cite{flux2}), trained on large-scale image datasets, attaining competitive results without the need of relying on video-based denoising. Due to its simplicity and efficiency, we choose ImageWAM to demonstrate our findings.

\paragraph{Gradient control in WAMs and VLAs.}
Fine-tuning of World Models into WAMs inherits the typical problems of continual learning or transfer learning, such as catastrophic forgetting~\cite{mccloskey1989catastrophic,french1999catastrophic}. Some works attempt to tackle this issue with routing~\cite{jiang2026rewam}, or multi-step training~\cite{lv2026realtimewam}. In VLAs, Knowledge Insulation~\cite{driess2025knowledge} proposed to stop the action loss gradient into the VLM for the whole training. However, it transfers the knowledge to the VLM by adding discrete action tokens to it to be predicted in an autoregressive way. Our proposed DAGR adds a time axis to this picture in the WAM framework; we observe that isolation is beneficial only for a certain number of steps: not releasing the gradient results in performance degradation.

\paragraph{Optimization.}
In many training scenarios, deficits imposed during a critical period in early training can become impossible to recover in later stages~\cite{achille2019critical}. A common technique to avoid this scenario is learning-rate warmup~\cite{goyal2017largebatch}. Similarly, stop-gradient is a standard tool for deciding which objective shapes which parameters~\cite{vandenoord2017vqvae,grill2020byol,chen2021simsiam}. This effect is also remarkable when the training includes several objectives~\cite{caruana1997multitask,ruder2017overview}. This has motivated the development of different techniques such as loss weighting~\cite{kendall2018uncertainty,chen2018gradnorm}, multi-objective formulations~\cite{sener2018mgda,navon2022nashmtl}, and gradient surgery that removes conflicting components~\cite{yu2020pcgrad,wang2021gradvac,liu2021cagrad}. Careful comparisons find that tuned scalarization is often competitive with these methods~\cite{kurin2022unitary,xin2022mtohelp}. Linear probing then fine-tuning (LP-FT~\cite{kumar2022lpft}) tackles the problem of random initialization when fine-tuning a model to a downstream task. A random initialization of a model head can incur in large gradients that affect the rest of the backbone. LP-FT proposes first to isolate these gradients from the backbone by linear-probing. The later fine-tuning is then expected to produce meaningful gradients to the backbone. We test a similar approach in this paper, showing that in the domain of WAMs this technique does not suffice to attain best results.

\section{Method}
\label{ssec:method}

\subsection{Preliminaries: ImageWAM}
\begin{wrapfigure}[21]{R}{0.5\textwidth}
\begin{center}
    \vspace{-5pt}
   \includegraphics[width=0.92\linewidth]{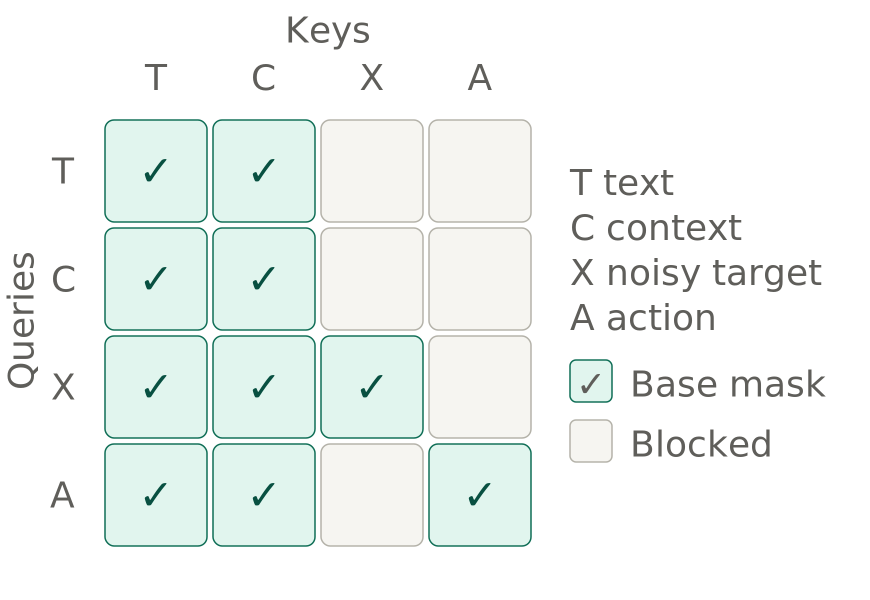}

   \caption{The attention mask in ImageWAM. The action tokens attend only to text and context tokens. Because the backbone loss is applied to the noisy target output, the context tokens at the intermediate layers of the backbone are responsible for carrying the contextual information necessary for the correct denoising, as well as for the correct action prediction. 
   }
   \label{fig:mot_attn}
\end{center}
\end{wrapfigure}

In a nutshell, ImageWAM~\cite{zhang2026imagewam} is a variant of FastWAM~\cite{yuan2026fastwam}, whereby the Video DiT is replaced by an image editing backbone. While FastWAM's Video DiT is trained to denoise a video chunk, ImageWAM leverages on an image editing backbone, expected to produce the next frame in a given horizon, provided only the first frame of the input video chunk. More specifically, ImageWAM builds on an image editing model, $u_\phi$, such as OmniGen2~\cite{wu2025omnigen2} or Flux.2 \cite{flux2}, by attaching an action policy $v_\theta$ to it. The general form of attachment is a Mixture of Transformers (MoT~\cite{liang2025mixtureoftransformerssparsescalablearchitecture}), with shared attention. The image editing backbone takes a current observation $o_t$ and task instruction $l$ as inputs, and is tasked to produce the future observation at some horizon $H+1$, i.e. $\hat{o}_{t+H+1}$. The action policy then reuses the intermediate transformer key-value caches produced during the denoising as conditioning context for action generation. At inference, only a single denoising step at a fixed timestep $\tau$ is performed by the image editing model, to populate the KV-cache for the action policy. To avoid the action policy to attend to a different feature distribution at training and inference time, the attention between the action tokens and the future noisy observations is disabled, and only the attention between the action tokens and the clean current observation is maintained (see~\cref{fig:mot_attn}).

The input tokens are grouped as text (T), context (C), future noisy observation (X), and action (A). The context and future noisy observations are represented by latents $z_t$ and $\hat{z}^\tau_{t+H+1}$, with $\hat{z}^\tau_{t+H+1} = (1 - \tau) z_{t+H+1} + \tau \epsilon_z$, respectively. $z_t = E(o_t)$ is the encoded latent representation of observation $o_t$, and $\epsilon_z \sim \mathcal{N}(0,1)$ is random noise. Both branches are jointly trained using flow matching:
\begin{align}
\Limg &= \mathbb{E}\,\big\|u_\phi(\hat{z}^\tau_{t+H+1}, \tau \mid z_t, l) - (\epsilon_z - z_{t+H+1})\big\|_2^2, \\
\Lact &= \mathbb{E}\,\big\|v_\theta(\hat{a}^\sigma_{t}, \sigma \mid z_t, l, C^{\tau}) - (\epsilon_a - a_t)\big\|_2^2,
\end{align}
where $C^{\tau}$ denotes the backbone's per-layer keys and values at editing time $\tau$, and $\hat{a}^\sigma_t = (1 - \sigma) a_t + \sigma \epsilon_a$ is the input noisy action. $\Limg$ refers to the backbone's denoising loss. We use ``img" to refer to the fact that ImageWAM is image-based and not video-based. 
The full model is trained by minimizing the total loss $\mathcal{L}_{\phi, \theta} = \Limg + \Lact$.

At inference, the noisy targets are fully dropped: the editing backbone applies a single forward pass on the text and context tokens, populating the K,V transformer caches. The action DiT reads these during the denoising stage. In this scenario, the action tokens use a similar readout both at training and inference. The tokens corresponding to the clean context are expected to carry the video dynamics, despite the fact that no loss is directly applied to them.

\subsection{Motivation}
\label{ssec:motivation}
\begin{figure}[t!]
    \centering
    \subfloat[\centering]{{\includegraphics[width=0.33\linewidth]{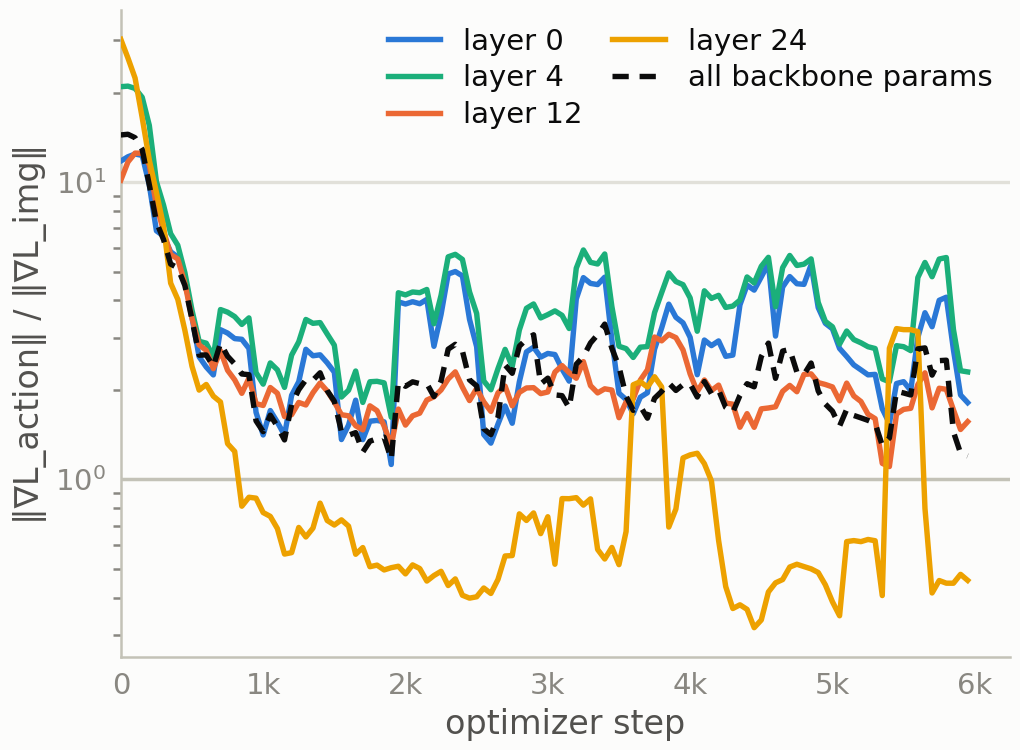} }}
    \subfloat[\centering]{{\includegraphics[width=0.33\textwidth]{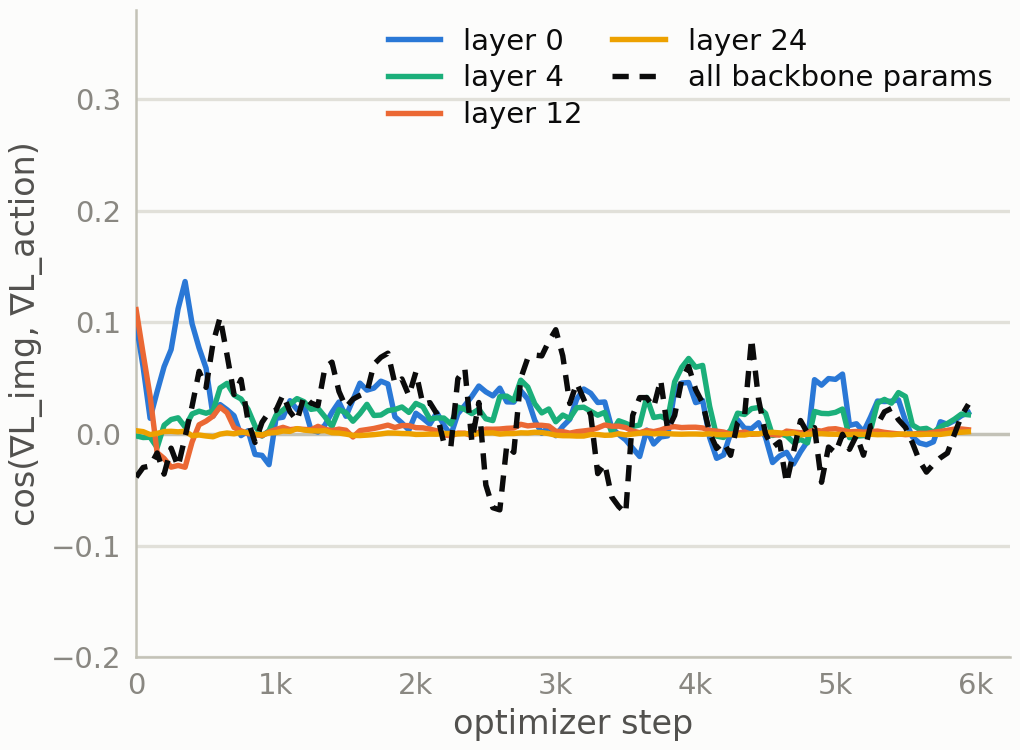} }}%
    \subfloat[\centering]{{\includegraphics[width=0.33\textwidth]{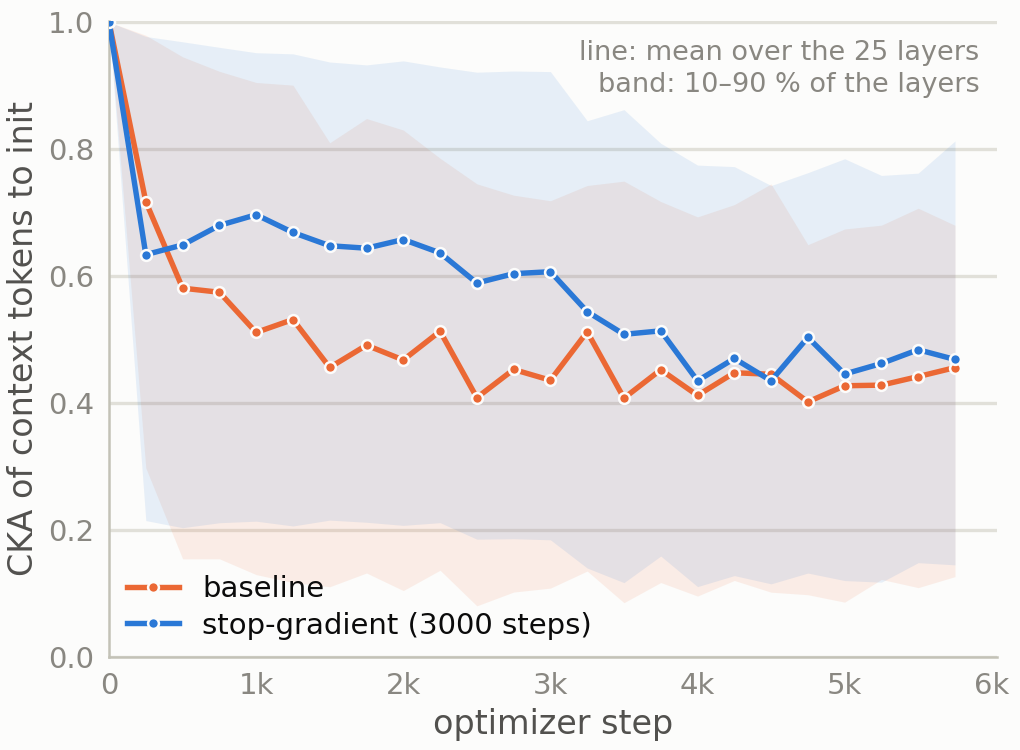} }}%
    \caption{\textbf{a)} Effect of action gradient in the editing backbone. We represent the ratio of gradient norms $\|\nabla_\phi\Lact\|/\|\nabla_\phi\Limg\|$ in the baseline run, for four of the 25 layers and for all backbone parameters (log scale). At initialization the action gradient is about an order of magnitude larger than the $\Limg$ gradient. It falls to roughly 2--3$\times$ within the first 500--1,000 steps and stays at or above 1 in every layer except the last, where it settles near 0.5.  \textbf{b)} We represent the cosine similarity between the gradient of the image loss and the action loss when reaching layers $0, 4, 12, 24$ (blue, green, red and yellow, respectively), and the average cosine similarity on all backbone parameters (black, dashed line). The orthogonal direction between both gradients, along with the ratio of the magnitude shown in a), point to the action loss dominating the gradient updates early in training before the backbone can adapt to the target environment. \textbf{c)} We train a model for 6000 iterations with a stop-gradient window of 3000 iterations to illustrate the feature drift. We represent the Centered Kernel Alignment (CKA) of the context tokens at each training iteration ($X_{ctx}$) w.r.t. the ones corresponding to the initial checkpoint. A lower CKA indicates a larger feature drift. The blue line corresponding to the stop-gradient version (i.e. a shortened version of our proposed DAGR), indicates that the feature drift is delayed w.r.t. the baseline (orange line). By delaying the feature drift, the backbone has a window to adapt to the target environment before committing to delivering a good conditioning to the action policy. }%
    \label{fig:graphim}%
\end{figure}

The backbone $u_\phi$ is initialized from a pre-trained model, whereas the action policy is either initialized from random weights, or from a derived version of the backbone weights. Importantly, despite the fact that the action tokens do not attend to the noisy latent tokens in the shared attention, the action loss does influence the update in the backbone's parameters $\phi$. This is because there exists a path from $\Lact$ into $\phi$ through the keys and values the action queries read from the text and context tokens in every layer. These two conditions motivate the analysis we represent in \cref{fig:graphim} a), where we plot the ratio of $\|\nabla \Lact\|/ \|\nabla \Limg \|$ in the layers of the image editing backbone. It is clear that $\nabla \Lact$ dominates the update in the parameters $\phi$. We hypothesize that this domination is harmful specifically in early training: the backbone features are reshaped by the action loss before the visual objective has adapted them to the target environment. While this could be solely attributed to the difference in the gradient magnitudes, we experimentally observe that a simple gradient re-scaling does not suffice to overcome the lack of adaptation (\cref{tab:scaled_gradient}). The backbone benefits from an initial phase devoted to adapting to the target environment, before receiving the action gradient. Additionally, we represent in \cref{fig:graphim} b) the cosine similarity between the gradients when reaching the editing backbone when training the baseline, and in \cref{fig:graphim} c) the feature drift during the training for both the baseline and our method. The gradients are for most layers and across the training mostly orthogonal. Considering the magnitude of the ratio $\|\nabla \mathcal{L}_{act}\| /\|\nabla \mathcal{L}_{img}\|$ shown in \cref{fig:graphim} a), we observe that the action loss is dominating the update direction of changes for the backbone. This indicates the motivation of having a form of gradient control for the backbone to adapt to the target environment before being influenced by the action loss. The feature drift shows that, with the action blocked, the loss falls faster while delaying the feature drift from the prertained representation for the context features.

\subsection{Delayed Action-Gradient Release (DAGR)}
\label{ssec:proposed}
To mitigate the aforementioned problem, we propose a Delayed Action-Gradient Release approach (DAGR). Let $K_b^{\ell}, V_b^{\ell}$ be the backbone's text and context keys and values in layer $\ell$. We propose to replace the keys and values used to compute the action tokens' updates as:
\begin{equation}
\label{eq:stop_grad1}
\tilde K_b^{\ell} = g\,K_b^{\ell} + (1-g)\,\sg(K_b^{\ell}), \qquad g(e) = \mathbf{1}[\,e \ge k\,],
\end{equation}
\begin{equation}
\label{eq:stop_grad2}
    \tilde V_b^{\ell} = g\,V_b^{\ell} + (1-g)\,\sg(V_b^{\ell}), \qquad g(e) = \mathbf{1}[\,e \ge k\,],
\end{equation}
where $\sg$ is stop-gradient and $e$ the epoch. This operation does not affect the forward pass. However, during the first $e < k$ epochs, the backbone receives only $\nabla_\phi\Limg$. The Action DiT receives the full $\nabla_\theta\Lact$. After hitting epoch $e = k$, the training returns to identical to the baseline. The attention in the backbone is left untouched: $\Limg$ is unaffected. In our experiments, all runs train for 10 epochs. Setting $k{=}10$ would isolate the influence of the action loss into the backbone all throughout the training. We ablate the number of epochs, finding that $k$ between 1 and 5 attains the largest gains. Based on the absolute gain shown in \cref{tab:stopgrad_epochs}, we choose $k=3$ as our default setting. It is important to note that this approach does not add any parameters to the model, and does not require additional training data.

\section{Experimental setup}\label{sec:setup}
\subsection{Data}
\textbf{LIBERO and LIBERO-Plus.} For fair comparison, we follow the same training recipe as that of ImageWAM~\cite{zhang2026imagewam}. To ensure fair comparison, we trained all baselines first using the authors' official repository. We build all our experiments on top of the same code, maintaining all configurations except for the fields that are under investigation (see \cref{ssec:ablation}). We train our models on the full set of videos from the four suites of LIBERO~\cite{liu2023libero}, excluding the videos corresponding to failures. Contrary to most WAM/VLA methods, we train our models without relying on additional embodied pretraining (\textbf{P.T.}). We train our models only on the LIBERO~\cite{liu2023libero} benchmark; we use LIBERO-Plus~\cite{fei2026liberoplus} only to report zero-shot robustness.

\begin{table*}[t!]
\centering
\caption{\textbf{Zero-shot robustness on LIBERO-Plus}~\cite{fei2026liberoplus}. All methods are trained on standard LIBERO and evaluated on LIBERO-Plus. \emph{Pooled} is the weighted mean recomputed from the seven per-axis rates with the benchmark's episode weights, i.e.\ the official 10{,}030-episode metric. Shaded: methods with large-scale embodied pretraining. Bold: best results among the family of WAMs not using large-scale embodied pretraining. All our results represent the mean success over four trainings with different seeds (see \cref{sec:setup} (4-seed trainings)). $^\dagger$: results on FastWAM as reported by \cite{zhang2026imagewam}}
\label{tab:liberoplus_top10}
\setlength{\tabcolsep}{4pt}
\newcommand{\sh}{\rowcolor{gray!6}}
\newcommand{\sha}{\rowcolor{white!20}}
\resizebox{0.96\textwidth}{!}{%
\begin{tabular}{@{}llcccccccc}
\toprule
& Method & Camera & Robot & Lang. & Light & Bkgd. & Noise & Layout & Pooled \\
\midrule
\sh & & \multicolumn{7}{c}{\textit{VLAs}} & \\
\sh & Qwen-RobotManip-Context~\cite{yuan2026qwenrobotmanip} & 89.9 & 83.9 & 86.5 & 98.6 & 99.9 & 97.9 & 87.5 & 91.4 \\
\sh & REKI~\cite{marrie2026reki} & 93.2 & 75.6 & 88.5 & 97.7 & 98.4 & 98.6 & 84.7 & 90.4 \\
\sh & RLDX-1~\cite{kim2026rldx1} & 75.0 & 91.8 & 92.2 & 97.1 & 95.5 & 80.3 & 80.7 & 86.7 \\
\sh & & \multicolumn{7}{c}{\textit{WAMs}} & \\
\sh & InternW0-$\Delta$~\cite{internw0delta2026} & 90.6 & 91.1 & 92.9 & 95.8 & 99.4 & 94.0 & 88.4 & 92.8 \\
\sh & UniWAM~\cite{chen2026uniwam} & 92.0 & 89.5 & 92.2 & 97.9 & 97.6 & 94.3 & 84.6 & 92.2 \\
\sh & iFLYTEK-Embodied-Omni~\cite{zhang2026iflytekomni} & 84.8 & 85.5 & 84.6 & 98.4 & 94.3 & 92.4 & 91.2 & 89.6 \\
\sh & ZimaBlue~\cite{wu2026zimablue} & 58.1 & 88.9 & 91.5 & 98.0 & 91.5 & 93.1 & 86.1 & 85.9 \\
\sh \multirow{-10}{*}{\rotatebox[origin=c]{90}{\small{Embodied/Robot P.\,T.}}}
    & CKT-WAM~\cite{jiang2026cktwam} & 77.4 & 71.4 & 86.7 & 98.2 & 90.2 & 94.8 & 88.5 & 86.1 \\
\midrule 
\sha & $\Delta$WAM~\cite{deltawam2026} & 60.9 & \textbf{96.2} & 91.2 & 86.8 & \textbf{94.1} & 96.4 & 58.4 & 82.8 \\
\sha & MetaWAM~\cite{liangvideo} & \textbf{82.9} & 59.9 & 89.5 & 97.8 & 72.6 & 94.8 & \textbf{86.7} & 83.4 \\
\sha \cmidrule(lr){2-10}
\sha & FastWAM~\cite{yuan2026fastwam}$^\dagger$ & 16.4 & 44.5 & 68.9 & 78.2 & 53.7 & 37.7 & 60.7 & 50.0 \\
\sha & FastWAM~\cite{yuan2026fastwam} (reproduced) & 23.5 & 51.4 & 75.4 & 85.4 & 60.3 & 51.3 & 65.6 & 57.6 \\
\sha & DAGR ($k=3$) & 39.5 & 53.7 & 71.8 & 85.6 & 66.0 & 56.7 & 67.5 & 61.7 \\
\cmidrule(lr){2-10}
\sha & ImageWAM (OmniGen2)~\cite{zhang2026imagewam} & 80.0 & 49.2 & 70.9 & 82.6 & 69.4 & 77.1 & 71.8 & 71.3 \\
 \sha & ImageWAM (OmniGen2-reproduced) & 70.1 & 34.5 & 62.1 & 71.1 & 53.0 & 64.2 & 59.8 & 59.2 \\
\sha & DAGR ($k=3$) & 72.2 & 44.7 & 83.0 & 90.1 & 67.5 & 84.2 & 80.2 & 74.3 \\
\cmidrule(lr){2-10}
\sha & ImageWAM (FLUX.2 4B)~\cite{zhang2026imagewam} & 80.8 & 50.3 & 91.4 & \textbf{98.1} & 85.5 & 93.8 & 80.5 & 82.2 \\
\sha & ImageWAM (FLUX.2 4B-reproduced) & 78.8 & 50.0 & 90.7 & 96.5 & 87.8 & 94.0 & 80.3 & 81.8 \\
\sha & DAGR ($k=3$) & 81.3 & 75.5 & 91.6 & 97.0 & 89.8 & \textbf{96.6} & 85.6 & 87.8 \\
\cmidrule(lr){2-10}
\sha & ImageWAM (FLUX.2 9B)~\cite{zhang2026imagewam} & 79.8 & 58.7 & \textbf{95.2} & 96.1 & 91.2 & 93.3 & 83.1 & 84.6 \\
 \sha & ImageWAM (FLUX.2 9B-reproduced) & 79.4 & 58.0 & 93.4 & 96.8 & 91.4 & 95.3 & 84.6 & 84.8 \\
\sha \multirow{-14}{*}{\rotatebox[origin=c]{90}{\small{No P.\,T. data}}}& DAGR ($k=3$) & 80.5 & 76.4 & 93.5 & 97.2 & 91.1 & 96.2 & 86.3 & \textbf{88.3} \\
\bottomrule
\end{tabular}}
\vspace{2pt}
\end{table*}

\providecommand{\TBD}{\textbf{\textcolor{red}{TBD}}}

\noindent \textbf{RoboTwin 2.0}. We also test our models on RoboTwin 2.0~\cite{chen2025robotwin2}. RoboTwin is a large-scale simulated benchmark for bimanual robot manipulation. It includes 50 tasks, with two robot arms controlling diverse object layouts and scene conditions. Following the multi-task setting of prior work \cite{li2026lingbotva,yuan2026fastwam}, we train a single policy on demonstrations from all tasks, including 2,500 trajectories collected in clean scenes and 25,000 trajectories collected with heavy scene randomization. Following ImageWAM, the models are trained for 30k steps. We keep the same $30\%$ window, i.e. k=10k of 30k iterations. We evaluate each method under both clean and randomized test settings, and report the average success rate over 100 trials per task.

\subsection{Training details}
\noindent \textbf{Configuration.} Our main bulk of results is reported using FLUX.2-4B. However, we also experiment with FLUX.2-9B, OmniGen2, and FastWAM. On LIBERO, we use the two views (frontal and wrist) concatenated and reshaped to $224{\times}448$. We use a 16-frame horizon and 16-step chunks, AdamW (lr $10^{-4}$, $\beta{=}(0.9,0.95)$, weight decay 0.01, $5\%$ warmup-cosine), bf16. We train for 10 epochs at batch size of 10 per GPU, in 8 H100 GPUs. On LIBERO, 10 epochs corresponds to 34720 iterations. We select $k=3$ based on LIBERO-Plus results, but we observe that any value $k=\{1,3,5\}$ is within seed noise. 

\begin{figure*}[t!]
    \centering
    \subfloat[\centering]{{\includegraphics[width=0.33\linewidth]{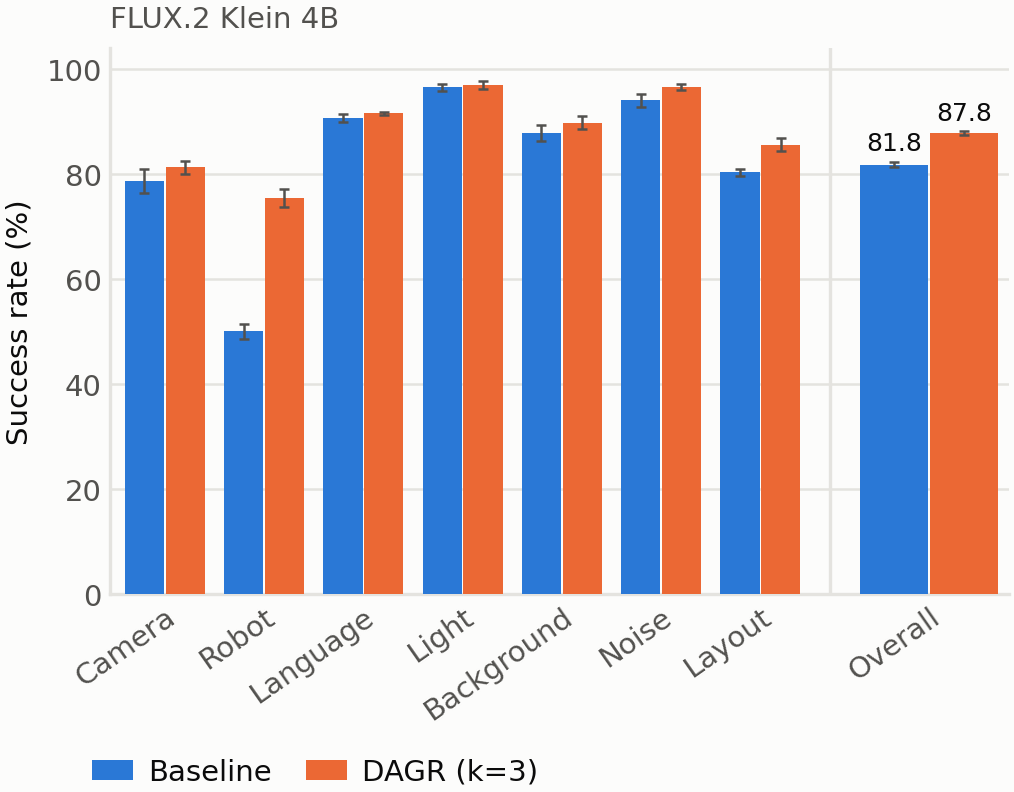} }}
    \subfloat[\centering]{{\includegraphics[width=0.33\textwidth]{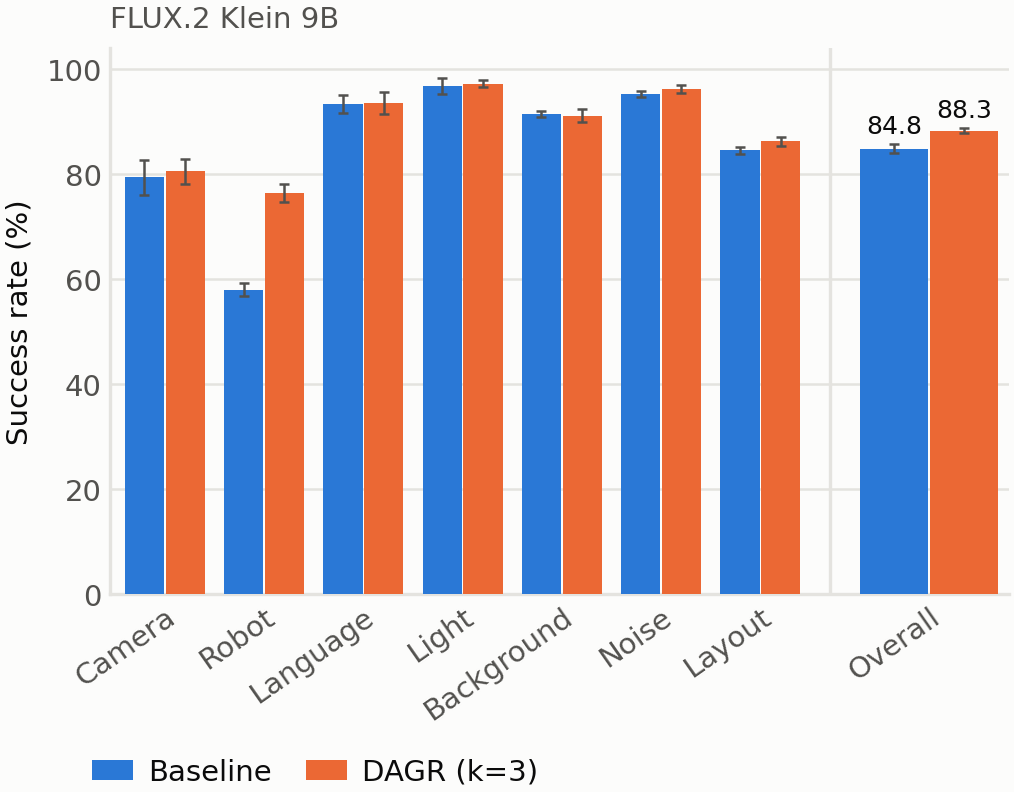} }}%
    \subfloat[\centering]{{\includegraphics[width=0.33\textwidth]{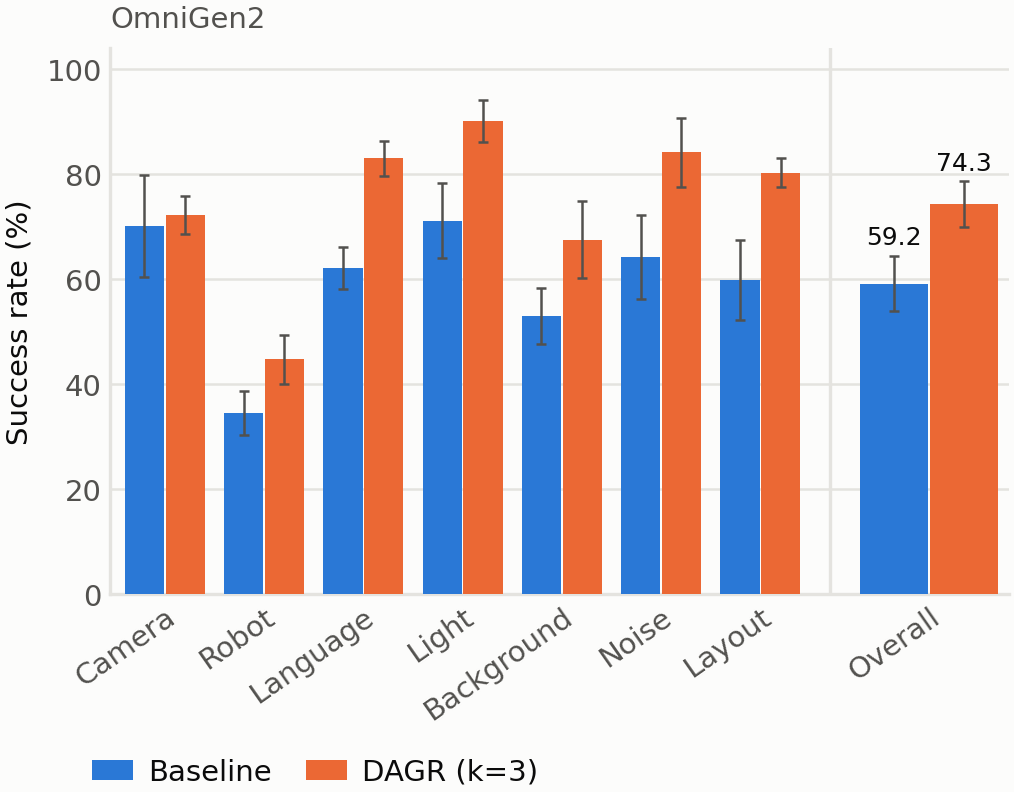} }}%
    \caption{a) \textbf{Results per category on LIBERO-Plus} (FLUX.2 4B). Our proposed approach improves the baseline in all categories, especially in the Robot Initial States. b) \textbf{Results per category on LIBERO-Plus} (FLUX.2 9B). We observe that the gain remains in a stronger backbone such as FLUX.2 9B. c) \textbf{Results per category on LIBERO-Plus} (OmniGen2). The variance between runs with OmniGen2 is significantly higher than with the other backbones. While we used the official ImageWAM code, we could not reproduce the reported OmniGen2 results. We report the gains w.r.t. our reproduced results. In any case, we observe that the variance across runs gets reduced thanks to the improvements that our method offers to the training.  }%
    \label{fig:categories}%
\end{figure*}

\noindent \textbf{4-seed trainings.} We observed that existing pipelines such as FastWAM and ImageWAM are very sensitive to initialization, which can cause a single run to drift in the results of $\pm 1$ point in the full LIBERO-Plus evaluation. Because evaluations are the result of a full roll-out, borderline tasks can all flip a score within different replications of the same model, causing a non-negligible shift in the total score. To avoid the results be a matter of one ``lucky run", we set all CUDA kernels to deterministic, and we train all our models using four different seeds (21, 42, 63, 84). Each of these runs is fully deterministic. We report the average over the four runs. In \cref{fig:categories} a) we also illustrate the per-category mean$\pm$std over the four runs for ImageWAM (FLUX.2 4B) on LIBERO-Plus. Additionally, we report the average mean and std for the ImageWAM (FLUX.2 9B) and OmniGen2 backbones on \cref{fig:categories} b) and \cref{fig:categories} c), respectively. We observed that the variability between seeds reduces as the models get better.

\section{Results}
\label{sec:experiments}

\subsection{Training dynamics}
\begin{figure}[t!]
    \centering
     \includegraphics[width=1.\linewidth]{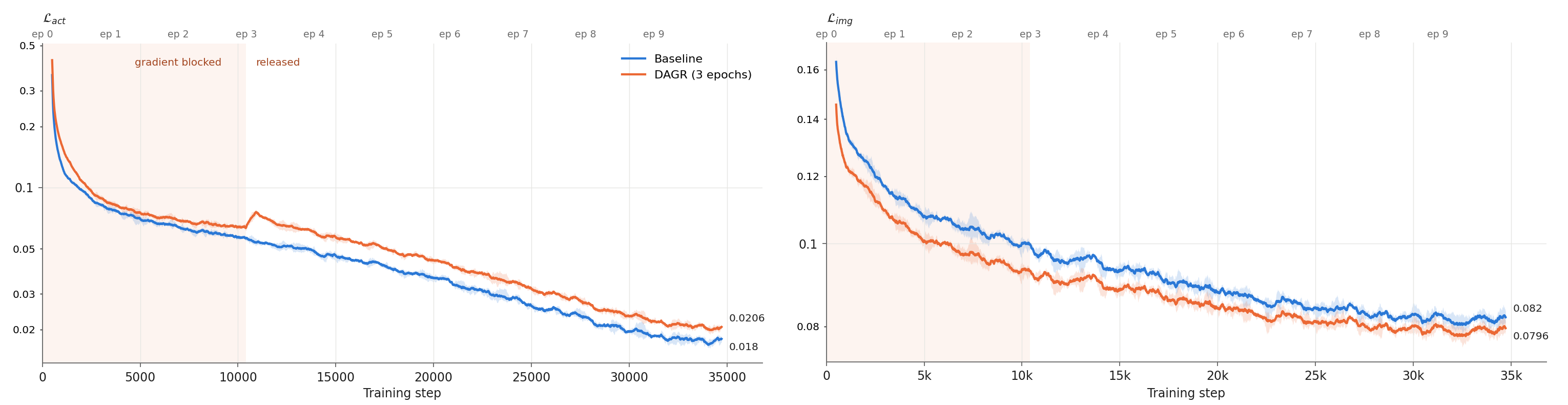}

   \caption{Training curves for both the baseline and the DAGR version on ImageWAM using Flux.2-4B. We plot the mean over 4 seeds with a band. The $\mathcal{L}_{act}$ is represented in log-scale. 
   }
   \label{fig:losses}
\end{figure}

We first analyze the training behavior of ImageWAM, and compare it against the behavior that our proposed DAGR induces to it. In \cref{fig:losses} we represent the training curve for $\mathcal{L}_{act}$ and $\mathcal{L}_{img}$ for the baseline (blue) and for our proposed approach (orange). We report the average over four seeds. We observe that $\mathcal{L}_{img}$ is consistently lower during the whole training when using our proposed approach. On the contrary, after the release the action loss $\mathcal{L}_{act}$ remains at around $14\%$ above the baseline at the end of the training. Yet, this configuration is consistently better on LIBERO-Plus, meaning that a better fit to the training actions does not necessarily translate into zero-shot robustness.

\subsection{Zero-shot evaluation on LIBERO-Plus} 
We follow prior work and evaluate our models in a zero-shot setting on LIBERO-Plus~\cite{fei2026liberoplus}. LIBERO-Plus contains 10,030 episodes over the four standard suites, spanning seven perturbation axes (Camera 1,599; Robot initial state 1,550; Language 1,537; Light 1,142; Background 1,076; Noise 1,601; Layout 1,525). There is one episode per instance, scored as pooled success. We report the performance per perturbation axis in \cref{tab:liberoplus_top10}, as well as the pooled performance, measured as the weighted mean. We report competing methods as reported by the authors, pooling the mean following the weighted mean as well for fair comparison. The results in \cref{tab:liberoplus_top10} illustrate how our proposed approach incurs a significant gain in all backbones (FLUX.2 4B and 9B, OmniGen2, and FastWAM). Interestingly, the lift is the largest for the lighter backbone: it brings the model from 81.8\% to 87.8\%. Our method brings ImageWAM to compete against methods that incorporate large-scale embodied pretraining. Our proposed approach sits below the state of the art methods of InternW0-$\Delta$~\cite{internw0delta2026}, UniWAM~\cite{chen2026uniwam}; however, it is important to note that we do not use external data to train our models, and the absolute lift in performance from ImageWAM needs to be analyzed in isolation.

We note that on OmniGen2 backbone, our reproduction, using the released code and configuration, reaches a 59.2$\pm$5.3 across four seeds, below the published score of 71.3. We were not able to identify the source of the gap. We observed however that this configuration is markedly less stable than FLUX.2 backbones. The delayed gradient release helps reduce the spread and raises the mean to 74.3$\pm$4.3. 

Overall, we observe the on the FLUX.2 backbones, the largest gains come in the ``Robot" and ``Layout" axes, where the baseline is weakest. Those axes where the baseline is strong move within seed noise. The one exception is FastWAM's ``Language" axis, where we observe the only degradation. Otherwise the gain is minor or null, but non-negative, making our proposed DAGR a robust training recipe. 

\subsection{LIBERO} We report the results for ImageWAM-FLUX.2-4B on the original LIBERO in \cref{tab:libero_res}. All our experiments are again the average over 4 seeds. We again reproduce the baseline using the official ImageWAM's repo, finding a discrepancy in the ``Long" axis. We could not identify any problem/difference in the code that would lead to this gap. We observe that for LIBERO the gain is reduced. However, it is worth noting that it validates our proposed training recipe as a mechanism to avoid the visual backbone be influenced by the action policy before having adapted to the target environment. 

\begin{table}[h]
\centering
\setlength{\tabcolsep}{3.5pt}
\caption{LIBERO results. We denote with P.T. the methods that used additional pre-training embodied/robot data. We re-run ImageWAM's baseline using four seeds, following the recipe released by the authors. A gap in the "Long" category seems to appear in all our runs. We did not find any implementation gap regarding our runs and that of ImageWAM's official repo. }
\label{tab:libero_res}

\begin{tabular}{l|c|cccc|c}
\toprule
Method & P.T. & Spatial & Object & Goal & Long & \textbf{Avg.} \\
\midrule
OpenVLA~\cite{kim2024openvla} & \cmark & 84.7 & 88.4 & 79.2 & 53.7 & 76.5 \\
GR00T N1~\cite{nvidia2025gr00t} & \cmark & 94.4 & 97.6 & 93.0 & 90.6 & 93.9 \\
$\pi_0$~\cite{black2025pi0} & \cmark & 96.8 & 98.8 & 95.8 & 85.2 & 94.1 \\
$\pi_{0.5}$~\cite{pi052025} & \cmark & \textbf{98.8} & 98.2 & \underline{98.0} & 92.4 & 96.9 \\
LingBot-VA~\cite{li2026lingbotva} & \cmark & \underline{98.5} & 99.6 & 97.2 & \underline{98.5} & \textbf{98.5} \\
Motus~\cite{bi2026motus} & \cmark & 96.8 & \underline{99.8} & 96.6 & 97.6 & 97.7 \\
FastWAM~\cite{yuan2026fastwam} & \xmark & 98.2 & \textbf{100.0} & 97.0 & 95.2 & 97.6 \\
ImageWAM~\cite{zhang2026imagewam} & \xmark & 97.2 & 99.2 & \textbf{98.8} & \underline{98.4} & \underline{98.4} \\
ImageWAM (repr.) & \xmark & 97.0 & 99.6 & 98.0 & 94.2 & 97.2 \\
DAGR ($k=3$) & \xmark & 98.5 & 99.7 & 97.8 & 94.8 & 97.7 \\
\bottomrule
\end{tabular}
\end{table}

\subsection{RoboTwin 2.0} We report the results for ImageWAM-FLUX.2-4B using RoboTwin 2.0 in \cref{tab:robotwin_results}. Our reproduced results are the average over 4 seeds as above. We again observe that our results, as well as those reported by \cite{zhang2026imagewam} are within the statistical bar for similar performance. This validates the same aspect mentioned for LIBERO, the early stop gradient does either benefit the model training or incurs in minor gains: it does not harm the training.

\begin{table}[t]
 \centering
\setlength{\tabcolsep}{3.5pt}
\caption{RoboTwin 2.0. ImageWAM is already a strong baseline for RoboTwin 2.0. Our reproduced results lie behind the reported results from \cite{zhang2026imagewam}. Our proposed DAGR maintains similar scores, making it a useful training approach that does not compromise performance.  }
\label{tab:robotwin_results}
\begin{tabular}{l|c|cc|c}
\toprule
Method & P.T. & Clean & Rand. & \textbf{Avg.} \\
\midrule
$\pi_{0}$~\cite{black2025pi0} & \cmark & 65.92 & 58.40 & 62.16 \\
$\pi_{0.5}$~\cite{pi052025} & \cmark & 82.74 & 76.76 & 79.75 \\
Motus~\cite{bi2026motus} & \cmark & 88.66 & 87.02 & 87.84 \\
LingBot-VA~\cite{li2026lingbotva} & \cmark & 92.90 & 91.50 & 92.20 \\
ABot-M0~\cite{yang2026abotm0vlafoundationmodel} & \xmark & 81.20 & 80.40 & 80.80 \\
FastWAM~\cite{yuan2026fastwam} & \xmark & 91.88 & 91.78 & 91.83 \\
ImageWAM~\cite{zhang2026imagewam} & \xmark & \textbf{93.20} & \textbf{93.56} & \textbf{93.38} \\
ImageWAM (repr.) & \xmark & 93.13 & 92.96 & 93.05 \\
DAGR ($k$=3) & \xmark & \textbf{93.20} & 93.13 & 93.17 \\
\bottomrule
\end{tabular}
 \end{table}

\section{Ablations}
\label{ssec:ablation}
We analyze where the gains are coming from by using the proposed DAGR. In particular, we want to answer the following questions: 1) Is DAGR just a form of model calibration? 2) Is it a hard version of a simple linear ramp-up? 3) Are the gains given by DAGR because of the gradient magnitude and not because of the backbone needing to first adapt to the target domain? 4) Is it because the action model is untrained and conflicts with the backbone? 5) Could it be that the results are simply the outcome of undertraining? Our analysis below shows that the main problem resides in the backbone needing to get adapted to the downstream domain, and that simply letting it adapt while shaping the features the action policy will read out, i.e. our DAGR approach, results in the highest gains. \\

\noindent {\color{blue}{\textbf{Ablation \#1: Is our delayed-gradient just calibration?}}} To answer to this question, we study whether a mere hundred iterations suffice to calibrate the models and compensate the training. We train our models (4-seeds each) with stop-gradient applied on $100$, $250$, and $500$ iterations only, respectively. Then, we train our models using an epoch-based approach as described in \cref{ssec:method}, using $k=0$, $k=1$, $k=3$, $k=5$ and $k=10$. The results are shown in \cref{tab:stopgrad_epochs}. The case $k=0$ is no stop-gradient at all, i.e. the baseline. The case $k=10$ is a scenario where the backbone never receives the action gradient. This would correspond to introducing a variant of the Knowledge Insulation approach \cite{driess2025knowledge} to the WAM family. However, Knowledge Insulation uses a VLM as a backbone, which is tasked with predicting a discrete version of the actions. Therefore the action error is introduced to the backbone in some way. 

The results in \cref{tab:stopgrad_epochs} illustrate that a calibration phase does not suffice to attain the best performance. A number of epochs between 1 and 5 gives the highest gain. However, not releasing the gradient at all, i.e. when $k=10$, results in a significant performance degradation, a backbone that is not adapted to the action policy using the action loss does not adapt to the environment as desired.

\begin{table}[h]
\centering
\small
\setlength{\tabcolsep}{3.5pt}
\caption{Ablation over the stop-gradient window $k$ (the action loss is detached from the backbone for the first $k$ of 10 epochs; $k=0$ is the baseline, $k=10$ never couples them). LIBERO-Plus success rate (\%).}
\label{tab:stopgrad_epochs}
\resizebox{0.7\textwidth}{!}{%

\begin{tabular}{lcccccccccc}
\toprule
$k$ & Cam. & Rob. & Lang. & Light & Bkgd. & Noise & Layout & Pooled\\
\midrule
0  & 78.8 & 50.0 & 90.7 & 96.5 & 87.8 & 94.0 & 80.3 & 81.8 \\
0 + 100 it. & 81.6 & 50.0 & 91.6 & 96.5 & 86.9 & 96.2 & 81.3  & 82.7\\
0 + 250 it.  & 82.4 & 49.2 & 92.3 & 95.7 & 86.0 & 96.0 & 81.9 & 82.8\\
0 + 500 it.  & 82.2 & 50.6 & 91.8 & 95.5 & 86.0 & 96.6 & 83.2 & 83.2 \\
1 & 81.6   &   69.0   &   92.4   &   97.9   &   91.2   &  96.4   &   86.2 & 87.3 \\
3  & 81.3 & 75.5 & 91.6 & 97.0 & 89.8 & 96.6 & 85.6 & 87.8 \\
5  & 80.4   &   76.0   &   92.2   &   96.5   & 90.4   &   93.7    &  87.1 & 87.5 \\
10  & 52.3 & 64.2 & 78.3 & 84.7 & 39.9 & 62.3 & 74.9 & 65.5 \\
\bottomrule
\end{tabular}
}
\end{table}


\noindent {\color{blue}{\textbf{Ablation \#2: Could a linear ramp-up suffice?}}} We study if a gradual release of the action loss gradient would also influence the results in a positive manner. In \cref{tab:release_schedule_compact} we observe that a linear ramp from scratch is already significantly better than the baseline, but does not attain the same results as our proposed approach. Additionally, we study an alternative where we add a ramp linear release after the hard release. The results show that this is statistically the same as our approach. 
\begin{table}[h]
\centering
\caption{Release schedule of the stop-gradient. Full LIBERO-Plus set, 4 training seeds; $\Delta$ is the seed-paired difference to the hard window (95\% confidence interval). A linear ramp that starts at step 0 does not fully benefit from a hard stop-gradient of 3 epochs. Ramping the contribution of the action loss after the hard window does not change the results.  }
\label{tab:release_schedule_compact}
\resizebox{0.7\textwidth}{!}{%
\begin{tabular}{lcc}
\toprule
Schedule & Overall & $\Delta$ \\
\midrule
No stop-gradient (baseline) & 81.8 $\pm$ 0.5 & $-6.0$ [$-7.1$, $-4.8$] \\
Linear ramp, epochs 0--3 & 84.7 $\pm$ 0.8 & $-3.1$ [$-4.7$, $-1.4$]  \\
Hard window, 3 epochs (ours) & 87.8 $\pm$ 0.4 & ref  \\
Hard window + ramp, epochs 3--6 & 87.9 $\pm$ 0.8 & $+0.1$ [$-1.6$, $+1.8$] \\
\bottomrule
\end{tabular}
}
\end{table}

\noindent {\color{blue}{\textbf{Ablation \#3: Can we simply scale the action gradients?}}} We also study if the reason for the underperforming results for the standard training are because of the magnitude of the action loss gradient and not simply because of its influence. To this end, we train a series of models where the backbone is updated according to $\nabla \mathcal{L}_{img} + \lambda \nabla \mathcal{L}_{act}$. We report the results in \cref{tab:scaled_gradient}. Each result is again the average over four seeds. We can see that an intermediate $\lambda$ is necessary to avoid the action loss to negatively influence the backbone during early training. We can see that almost suppressing the gradient ($\lambda=0.01$) helps the model attain big gains in the ``Robot" axis. However, the remaining axes are in need of that action-gradient. Our DAGR solves this conflict.  \\

\begin{table}[h]
\centering
\small
\setlength{\tabcolsep}{3.5pt}
\caption{Effect of scaling the action gradient when updating the backbone's parameters. An intermediate $\lambda$ benefits the backbone but is still not enough to achieve the best results.}
\label{tab:scaled_gradient}
\resizebox{0.7\textwidth}{!}{%

\begin{tabular}{lcccccccccc}
\toprule
$\lambda$ & Cam. & Rob. & Lang. & Light & Bkgd. & Noise & Layout & Pooled\\
\midrule
$\lambda=0.01$ & 65.8 & 75.2 & 86.1 & 89.4 & 67.2 & 81.8 & 80.0 & 77.9 \\
$\lambda=0.1$ &  78.0 & 68.3 & 92.9 & 97.4 & 83.9 & 94.7 & 84.2 & 85.2\\ 
$\lambda=0.3$ & 80.2 & 59.7 & 91.0 & 96.3 & 84.9 & 95.2 & 82.0 & 83.7\\
$\lambda=0.5$ &79.5 & 52.8 & 91.5 & 96.3 & 87.9 & 95.0 & 82.2 & 82.9 \\
\bottomrule
\end{tabular}
}
\end{table}

\noindent {\color{blue}{\textbf{Ablation \#4: What is the effect of the action policy being under-trained?}}} To answer to this question, we first analyze if a randomly initialized action projection can be harmful for the training because of its first gradient update. To rule out this effect, we also trained our model using a zero-initialized head. In this setting, the first gradient aligns the head parameters better than a random initialization. However, we observed no variation in the results: all four seeds were within the baseline runs (see \cref{tab:probes}). 

\begin{table}[h!]
\centering
\small
\setlength{\tabcolsep}{3.5pt}
\caption{We analyze if the undertraining of the action policy is a root cause of performance degradation. We first analyze the use of a zero-initialized action head to avoid early noisy gradients. Then, we analyze the effect of freezing the backbone for a safe period to let the action policy be sufficiently trained. We then observe what happens if we isolate the gradient at later stages during training. We finally study the effect of re-initializing the action policy after the stop-gradient epochs, observing that such approach does not incur in performance degradation relative to the baseline. }
\label{tab:probes}
\resizebox{0.7\textwidth}{!}{%
\begin{tabular}{lcccccccccc}
\toprule
 & Cam. & Rob. & Lang. & Light & Bkgd. & Noise & Layout & Pooled\\
\midrule
Zero-init & 78.6 & 49.7 & 91.6 & 96.4 & 86.6 & 94.2 & 82.4 & 82.1 \\
Freeze-3  & 71.2 & 58.0 & 82.1 & 90.1 & 82.5 & 88.9 &  73.7 & 77.4\\ 
SG-3to6  & 78.4 & 55.6 & 90.2 & 95.1 & 87.6 & 92.9 & 80.0 & 82.1\\
Re-init & 77.5 & 71.3 & 90.8 & 95.6 & 85.1 & 94.1 & 84.5 & 85.2 \\
\bottomrule
\end{tabular}
}
\vspace{-3pt}
\end{table}

We then study if a freeze-then-release approach could answer to whether the problem relies on the action policy being under-trained. To answer to this question, we freeze the backbone for three epochs and then resume the training as is. We observe that the results in \cref{tab:probes} indicate that the problem does not reside in the under-training of the action policy, but on the lack of clean adaptation of the backbone to the new environment before being handed the action loss gradient. Additionally, this setting includes the backbone losing 3 epochs of training, resulting in sub-par performance. To further confirm this setting, we also train a model using our DAGR approach, but we re-initialize the action policy after this first period. The results in \cref{tab:probes} (re-init) illustrate that the problem is mostly the backbone, and only partly the action policy being under-trained: after three epochs, the action-policy is re-initialized to random weights, but the backbone has already adapted to the target environment without interference from the action policy. If the problem was the undertraining of the action policy, the backbone would have suffered some sort of degradation.

Finally, we test whether the \textit{when} is also an important aspect of the action-gradient release. We study a case where both losses arrive to the backbone's parameters for a fixed set of 3 epochs, to then apply a stop-gradient approach until epoch 6, for further release. The results in \cref{tab:probes} indicate that such approach gives little or no gain w.r.t. the baseline.  \\

\noindent {\color{blue}{\textbf{Ablation \#5: Would longer training compensate for the early loss?}}} We finally investigate whether simply training the models for longer could suffice to achieve the reported gains. To this end, we train our models (4-seeds each) for 30 epochs, stretching the $5\%$ warm-up cosine to the total training length. We report the results in \cref{tab:num_epochs}. The results indicate that longer training helps the baseline, but not enough to achieve the reported gains with our proposed approach (84.0 vs 87.8). The fact that the ``Robot" axis moves only +3.1 points, contrary to the +25.5 of DAGR, indicate that without gradient isolation, the baseline incurs irreversible damage. Our method also benefits from longer training as well (87.8 vs 88.8), i.e. longer training is complementary to our proposed approach.

\begin{table}[h]
\centering
\setlength{\tabcolsep}{3.5pt}
\caption{We compare the baseline and our proposed DAGR on ImageWAM-FLUX.2-4B after training for 10 and 30 epochs. Our DAGR uses $k=3$ epochs for gradient release. We report LIBERO-Plus success rate (\%). The results indicate that longer training is beneficial in all cases; however, it does not suffice on the baseline to reach the same results as our proposed DAGR. On the other side, our DAGR approach, when combined with longer training, achieves a competitive 88.8. }
\label{tab:num_epochs}
\resizebox{0.8\textwidth}{!}{%
\begin{tabular}{lcccccccccc}
\toprule
 & Cam. & Rob. & Lang. & Light & Bkgd. & Noise & Layout & Pooled\\
\midrule
Baseline (10 ep) & 78.8 & 50.0 & 90.7 & 96.5 & 87.8 & 94.0 & 80.3 & 81.8 \\
Baseline (30 ep) & 84.2 & 53.1 & 88.4 & 96.5 & 89.9 & 96.7 & 84.2 & 84.0 \\
DAGR (10 ep) & 81.3 & 75.5 & 91.6 & 97.0 & 89.8 & 96.6 & 85.6 & 87.8 \\
DAGR (30 ep) & 82.3 & 77.5 & 91.7 & 97.7 & 90.0 & 97.4 & 87.7 & 88.8 \\
\bottomrule
\end{tabular}
}
\vspace{-3pt}
\end{table}

\section{Conclusion}
\noindent In this paper, we observe a drawback of World Action Models training, identifying that early release of action gradients into the visual backbone results in under-performing models. To overcome this limitation, we propose a training recipe based on delayed gradient release for the action loss to reach the visual backbone. We demonstrate that this simple approach exceeds the gains that longer training, gradient scale, or model adaptation can deliver. Our DAGR lifts ImageWAM to state of the art results among works not using additional embodied pretraining data.

{
    \small
    \bibliographystyle{plain}
    \bibliography{main_arxiv}
}

\end{document}